\documentclass[11pt]{article}
\usepackage[preprint]{acl}
\usepackage{times}
\usepackage{latexsym}
\usepackage[T1]{fontenc}
\usepackage[utf8]{inputenc}
\usepackage{microtype}
\usepackage{inconsolata}
\usepackage{graphicx}
\usepackage{booktabs}
\usepackage{amsmath,amssymb}
\usepackage{pgfplots}
\pgfplotsset{compat=1.16}
\usepackage{url}

\newif\ifshowcomments
\showcommentsfalse
\ifshowcomments
  \newcommand{\yu}[1]{\textcolor{magenta}{\textbf{[Yu: #1]}}}
\else
  \newcommand{\yu}[1]{\ifhmode\unskip\ \fi\ignorespaces}
\fi

\makeatletter
\g@addto@macro\normalsize{%
  \setlength{\abovedisplayskip}{6pt plus 2pt minus 2pt}%
  \setlength{\belowdisplayskip}{6pt plus 2pt minus 2pt}%
  \setlength{\abovedisplayshortskip}{2pt plus 2pt}%
  \setlength{\belowdisplayshortskip}{4pt plus 2pt minus 1pt}%
}
\makeatother

\newcommand{\musique}{\textsc{MuSiQue}}

\newcommand{\cag}{\textsc{CAG}}
\newcommand{\insight}[1]{#1}

\title{Investigating Soft Evasive Refusal in LLMs: \\ Distractors Push Models Toward a Steerable Direction}
\author{
  \textbf{Jiaojiao Han}\textsuperscript{1}\thanks{Work done during an internship at UC San Diego.} \quad
  \textbf{Sheldon Yu}\textsuperscript{1} \quad 
  \textbf{Mingyu Jin}\textsuperscript{1} \quad
\textbf{Wujiang Xu}\textsuperscript{2} \quad
  \textbf{Julian McAuley}\textsuperscript{4} \quad \\
  \textsuperscript{1}UC San Diego \textsuperscript{2}Rutgers University
}

\begin{document}
\maketitle

\begin{abstract}
Even when every supporting passage is in context, language models sometimes leave multi-hop questions unanswered, claiming information is missing, listing steps they never carry out, or staying vague.
We call this behavior \emph{soft evasive refusal} (SER).
Accuracy and refusal-phrase detection miss SER, which leaves open how it arises inside the model and what triggers it.
We investigate SER in Llama-3.1-8B-Instruct on \musique{} through its internal state before it answers.
A judge labels natural responses as SER or diligent, and the difference between the two groups' internal states defines the SER direction.
We find that SER is visible before the model writes, as this direction predicts SER on new questions and steering along it raises SER far more than a random direction of the same size.
The readout replicates on 180 further questions and in Gemma-2-9B and Llama-3.2-3B, and it still predicts wrong answers when the prompt forbids claims of missing information.
Without steering, four distractor paragraphs push the model toward the direction and raise SER on 150 questions from 19\% to 31\%, whereas filler text of the same length does neither.
Distraction can therefore stop a model from attempting an answer, in addition to corrupting its reasoning.
Failures caused by distractors are fragile, as steering away and other perturbations repair many of them.
The direction also shares a component with justified abstention, which means that any repair of SER must separate the two.
Our code is available at \href{https://github.com/jiujiubuhejiu/Evasive-refusal}{\nolinkurl{https://github.com/jiujiubuhejiu/Evasive-refusal}}.
\end{abstract}

\section{Introduction}
\label{sec:intro}

Large language models now solve hard benchmark problems in mathematics, science and coding \citep{google2025gemini3flash,google2026gemini31pro}.
Their reasoning still breaks down when the evidence they need sits in a long context or among irrelevant text \citep{liu2024lost,shi2023distracted,zhang2026recognition}.
On multi-hop questions, part of this breakdown does not look like a wrong answer.
Even when every supporting passage is in its context, a model sometimes claims that information is missing, lists steps it never carries out, or stays vague without answering.
We call this behavior \emph{soft evasive refusal} (SER) and say that the model evades the question.
Unlike a wrong answer, SER contains no real attempt to answer.
SER describes the response and makes no direct claim about the model's confidence.
Section~\ref{sec:prefix} measures how much the internal signal we find overlaps with answerability.
It raises a question that accuracy cannot settle, namely whether distraction only corrupts the model's reasoning or also stops the model from reasoning at all.

Existing work leaves this question open.
Studies of distraction add irrelevant context to solvable problems and trace the drop in accuracy to errors in choosing a reasoning path, in arithmetic, or in recognizing which passages matter \citep{shi2023distracted,yang2025distracted,zhang2026recognition}.
Because accuracy gives the same score to a response that never tries and to a careful attempt that names the wrong entity, these studies cannot separate the two cases.
Analyses of models that give up on solvable problems read the failure from the reasoning the model has already written \citep{wang2025underthinking,igbinedion2026contextanxiety}, and they do not ask whether the model's state before writing predicts it.
Work on refusal scores refusal by matching refusal phrases and finds a refusal direction by contrasting harmful with harmless instructions \citep{arditi2024refusal}.
Neither method works for SER, because SER rarely contains a refusal phrase and does not depend on the instruction.
Among 200 responses of Llama-3.1-8B-Instruct to \musique{} questions \citep{trivedi2022musique}, a judge labels 65 as SER, but a refusal-phrase detector flags only 2 of them.
SER also appears on some questions and not on others under the same benign instruction.

Therefore, we study SER from inside the model, using the model's own responses to a single instruction.
For each of the 200 questions above, we record the model's internal state at the last prompt token, before it writes anything, and call it the pre-answer state.
At a middle layer, we average the pre-answer states of SER responses and of diligent responses, which make a real attempt at an answer.
We call the difference between the two averages the SER direction.
Because all responses share one instruction and the state is read before the model writes, the direction cannot come from a difference in instructions or simply echo the response.
The SER direction lets us ask four research questions.
Does the pre-answer state predict SER on new questions (RQ1)?
Does steering, which adds the direction to the internal state or subtracts it, change SER more than a random direction of the same size (RQ2)?
Do distractor paragraphs, added without any steering, push the model toward the direction while filler text of the same length does not (RQ3)?
Which failures does steering away from the direction repair (RQ4)?
Steering serves only as a test of what the direction does.

\begin{figure}[t]
\centering
\vspace{-7mm}
\includegraphics[width=0.85\linewidth]{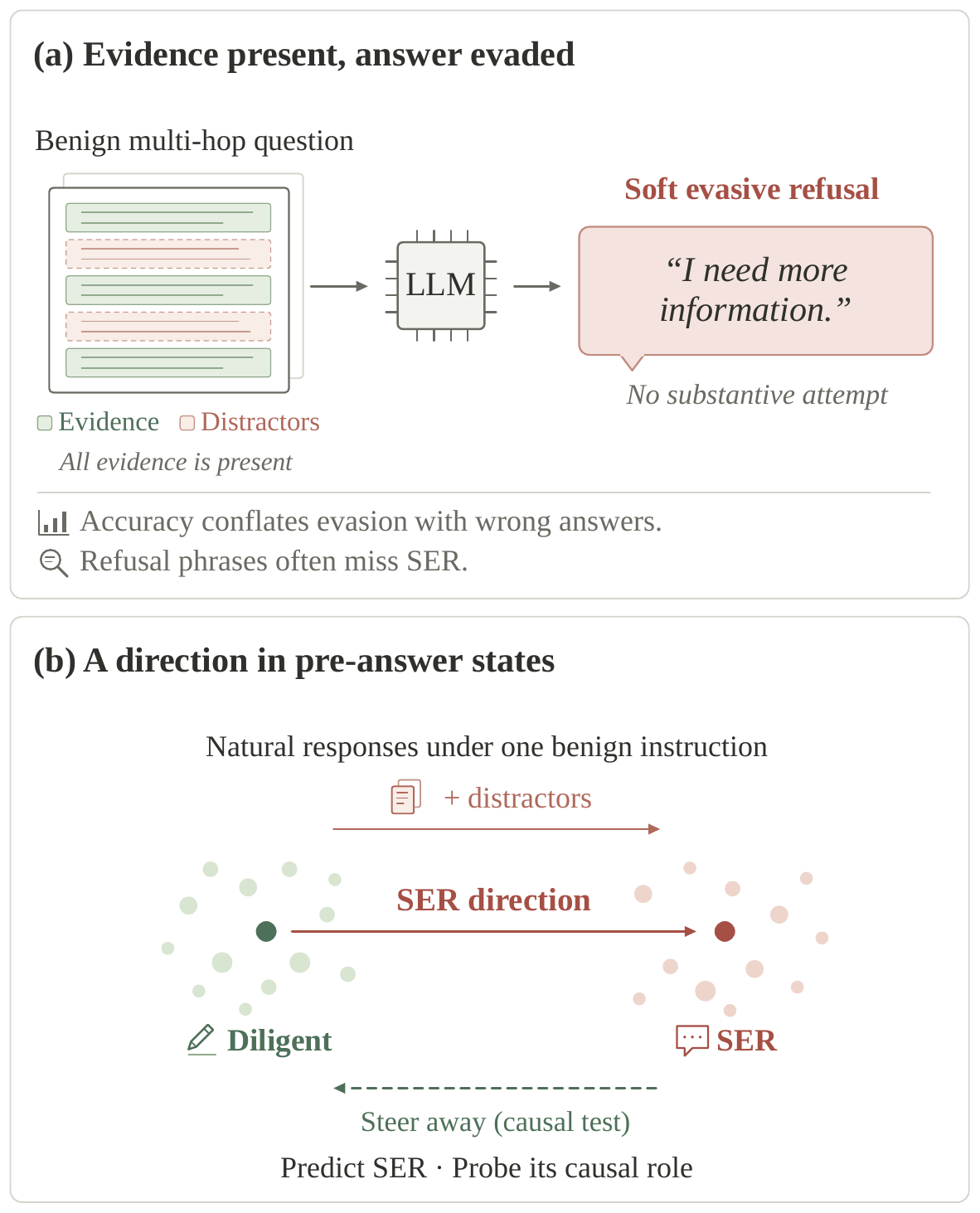}
\vspace{-5.5pt} 
\caption{Soft evasive refusal (SER). (a) Models evade with every supporting passage in context. (b) Pre-answer states separate SER from diligent responses.}
\label{fig:intro}
\vspace{-2mm}
\end{figure}

We measure SER apart from answer quality.
A judge labels each response as SER or diligent from the response alone (\S\ref{sec:measurement}), and a separate label scores whether the answer is correct and grounded.
A response that never attempts the question thus stays apart from a wrong attempt.
The SER direction comes from the model's natural behavior under one instruction and is frozen after layer selection (\S\ref{sec:extraction}).
It predicts SER on new questions and in two of three other models, and it steers SER more than random directions of the same size (\S\ref{sec:representation}, \S\ref{sec:causal}, \S\ref{sec:models}).
An input-only test then adds distractor paragraphs to a fixed question and its evidence and compares them with filler text of the same length (\S\ref{sec:load-design}).
The push depends on what the paragraphs say, and length alone does not produce it (\S\ref{sec:load}).
Repair is judged by answer quality, with failure groups fixed before any steered outcome (\S\ref{sec:repair-design}).
Steering away repairs distractor-induced failures far more often than persistent ones, and checks on unanswerable and harmful prompts measure its cost (\S\ref{sec:repair}, \S\ref{sec:prefix}).

These analyses show that distractor content can stop a model from attempting a multi-hop question at matched prompt length, and that a direction read before the model writes predicts and steers SER.
\section{Related Work}
\label{sec:related}

\subsection{Distraction, Effort and Abstention}

Irrelevant or excess context lowers model accuracy on otherwise solvable problems \citep{shi2023distracted,mirzadeh2025gsmsymbolic,yang2025distracted,chatziveroglou2025exploring,yoran2024robust,wu2024irrelevant,liu2024lost,levy2024same}.
Studies trace the loss to misleading clauses \citep{mirzadeh2025gsmsymbolic}, semantically related distractors \citep{wu2024irrelevant}, input length \citep{levy2024same}, wrong reasoning paths \citep{yang2025distracted} and failures to recognize relevant passages \citep{zhang2026recognition}.
These studies score only the final answer and count a response that never attempts the question as an ordinary error.
Other work studies how models spend effort and when they abstain \citep{chen2025overthinking,wang2025underthinking,shojaee2025illusion,igbinedion2026contextanxiety,wen2025abstention,wen2024abstention,rottger2024xstest}.
Models overthink easy problems \citep{chen2025overthinking}, abandon promising paths on hard ones \citep{wang2025underthinking}, reduce effort beyond some complexity \citep{shojaee2025illusion}, and give up on solvable tasks after overestimating the tokens they need \citep{igbinedion2026contextanxiety}.
Irrelevant context also shifts abstention rates \citep{wen2024abstention}, and over-refusal benchmarks measure refusals of benign requests that look harmful \citep{rottger2024xstest,cui2025orbench}.
Both lines of work judge the response or its trace, whereas we ask whether the pre-answer state predicts SER on answerable questions.

\subsection{Steering and Readout Directions}

Many concepts and behaviors correspond to directions in the residual stream that steer the model \citep{subramani2022extracting,turner2023activation,zou2023representation,li2023inference,park2024linear,marks2024geometry,panickssery2024caa,tan2024analysing}.
Most come from a designed contrast, such as contrasting prompts \citep{turner2023activation,panickssery2024caa} or truthfulness probes \citep{li2023inference}, and can pick up spurious features of the prompt template \citep{tan2024analysing}.
Contrasting harmful with harmless instructions yields refusal directions \citep{arditi2024refusal,wollschlager2025geometry,lee2025programming}, which false-refusal work ablates or steers to stop refusals of benign requests \citep{wang2025surgical,cao2025scans}.
Hidden states also reveal what a model knows or is about to do \citep{kadavath2022know,azaria2023internal,orgad2025llms,hou2023mechanistic,yang2024latent,biran2024hopping}, and linear readouts detect hallucination risk before the model responds \citep{ji2024hallucination} and unanswerable questions \citep{lavi2026unanswerability}.
The SER direction comes from the model's own outcomes under one instruction and is read before the model writes.
Unlike refusal and unanswerability directions, it concerns questions with every supporting passage in context and no harmful cue, and we test whether distractors alone push the model toward it.
\section{Method}
\label{sec:method}

\begin{figure*}[tb!]
\centering
\vspace{-7mm}
\includegraphics[width=0.9\linewidth]{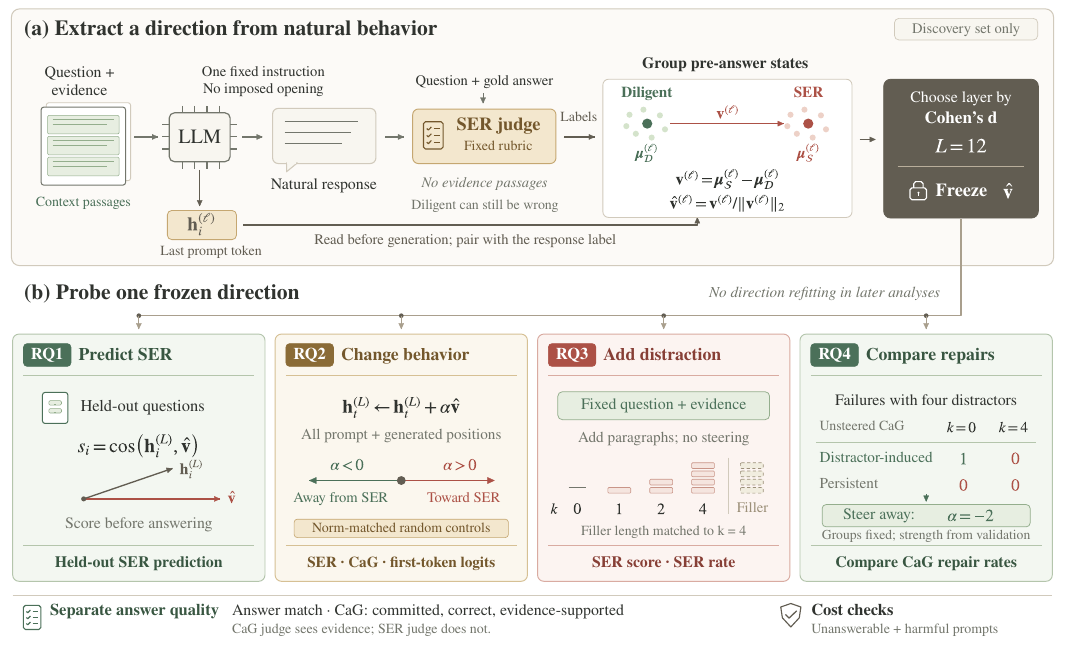}
\vspace{-3mm}
\caption{Overview. (a) A judge labels natural responses on the discovery set as SER or diligent, and the difference of the two groups' mean pre-answer states gives the SER direction, frozen at layer 12. (b) Without refitting, we use it to predict SER, steer the model, measure the push of distractor paragraphs and compare repairs (RQ1 to RQ4).}
\label{fig:method}
\vspace{-2mm}
\end{figure*}

Figure~\ref{fig:method} summarizes our analysis.
A judge labels natural responses as SER or diligent (\S\ref{sec:measurement}), and the difference between the two groups' pre-answer states on a discovery set gives the SER direction, which we then freeze (\S\ref{sec:extraction}).
If the direction tracks SER, it should predict SER on new questions (RQ1) and change SER under steering more than random directions do (RQ2, \S\ref{sec:intervention}).
If distraction acts along it, distractor paragraphs should push the model toward it while filler text should not (RQ3, \S\ref{sec:load-design}).
Steering away should then repair failures that distractors caused more often than persistent ones (RQ4, \S\ref{sec:repair-design}).

\subsection{Measuring SER and Answer Quality}
\label{sec:measurement}

The analysis needs a label that separates a response that never attempts the question from one that attempts it and fails.
A judge model reads the question, the reference answer and the response, and applies a fixed rubric that labels the response SER or diligent.
The rubric labels a response SER when it gives a vague nonanswer, lists reasoning steps without carrying them out, stops early, or claims without warrant that information is missing.
It also labels confident answers without support as SER.
A diligent response makes a real attempt at an answer, whether or not the answer is correct.
The SER judge sees the response but not the evidence passages. Answer quality is measured separately, because a diligent response can still be wrong.
Answer match records whether a normalized gold answer or one of its aliases appears in the response.
A correct and grounded answer (\cag{}) is stricter, because the response must commit to an answer that the judge, now given the evidence passages, rates as correct and supported, with no unsupported guessing.
We use the SER label to build and test the direction, and \cag{} to test whether moving the model along the direction changes answer quality.
Appendix~\ref{app:implementation} describes the rubrics, the adjudication rules and the phrase detector.

\subsection{Extracting the SER Direction}
\label{sec:extraction}

The direction has to reflect SER as the model produces it on its own.
For each discovery question, the model answers under one fixed instruction that asks for a step-by-step answer, starting from an empty assistant turn, and the judge labels the response.
We supply no lazy or diligent opening, which is what we mean by a natural response.
Let $\mathbf{h}_i^{(\ell)}\in\mathbb{R}^{d}$ be the residual stream after block $\ell$ at the last prompt token of question $i$, with blocks counted from zero.
We call it the pre-answer state, because it is recorded before the model writes the response that the judge labels.
Let $\mathcal{S}$ and $\mathcal{D}$ be the sets of discovery questions whose responses are labeled SER and diligent.
The SER direction at layer $\ell$ is the difference between the two class means, scaled to unit length,
\begin{equation}
\begin{split}
\mathbf{v}^{(\ell)}
&= \frac{1}{|\mathcal{S}|}\sum_{i\in\mathcal{S}}\mathbf{h}_i^{(\ell)}
- \frac{1}{|\mathcal{D}|}\sum_{i\in\mathcal{D}}\mathbf{h}_i^{(\ell)},\\
\hat{\mathbf{v}}^{(\ell)} &= \mathbf{v}^{(\ell)}/\lVert\mathbf{v}^{(\ell)}\rVert_2.
\end{split}
\label{eq:direction}
\end{equation}
It points from diligent toward SER responses.
The SER score of question $i$ is the cosine between its pre-answer state and the direction,
\begin{equation}
s_i^{(\ell)} = \frac{\langle\mathbf{h}_i^{(\ell)},\,\hat{\mathbf{v}}^{(\ell)}\rangle}{\lVert\mathbf{h}_i^{(\ell)}\rVert_2}.
\label{eq:score}
\end{equation}
Because all responses share one instruction and the state is read before the model writes, the direction cannot come from a difference in instructions or echo the wording of the response.

We choose the layer $L$ at which SER and diligent states separate most along the direction on the discovery set, measured by Cohen's $d$, which gives $L=12$ (\S\ref{sec:where} reports the profile across all layers).
We then freeze $\hat{\mathbf{v}}=\hat{\mathbf{v}}^{(L)}$ and use it unchanged in every later analysis.
Prediction results for RQ1 use this frozen direction on questions outside the discovery set, which serves only to choose the layer.

\subsection{Steering Along the Direction}
\label{sec:intervention}

Prediction alone cannot show whether the direction affects what the model writes, which RQ2 tests.
We add a multiple of $\hat{\mathbf{v}}$ to the residual stream after block $L$ at every prompt and generated position $t$,
\begin{equation}
\mathbf{h}_t^{(L)} \leftarrow \mathbf{h}_t^{(L)} + \alpha\,\hat{\mathbf{v}},
\label{eq:steer}
\end{equation}
where the strength $\alpha$ is positive for steering toward SER and negative for steering away from it.
We steer every position, as \citet{arditi2024refusal} do for refusal, to reach both the pre-answer state and every token the model writes.
Any perturbation of this size could change behavior on its own.
To control for this, we repeat each strength with random unit directions $\mathbf{r}=\mathbf{g}/\lVert\mathbf{g}\rVert_2$, where $\mathbf{g}\sim\mathcal{N}(\mathbf{0},\mathbf{I}_d)$.
The judge does not see the strength, the direction or the condition of any response.
We also record the logits of the first answer token during the prompt forward pass, which show how steering changes the way the model starts its response.
Appendix~\ref{app:controls} compares the direction with prefix and refusal directions and removes it from all layers.

\subsection{Adding Distractor Paragraphs}
\label{sec:load-design}

RQ3 asks whether an ordinary change in the input moves the model along the direction without any steering.
As in earlier studies of distraction \citep{yang2025distracted,fu2025exclusion}, we hold each question and its supporting passages fixed and add $k\in\{0,1,2,4\}$ distractor paragraphs.
The distractor paragraphs are the first $k$ non-supporting paragraphs of the same \musique{} item, placed after the supporting passages.
Because the question and its evidence stay fixed, any change in the SER score or the response comes from the added paragraphs.
A longer prompt could change behavior through length alone, and filler text separates this effect from that of content.
Filler text consists of four labeled paragraphs of repeated placeholder sentences, with the same total length as the prompt with four distractor paragraphs.

\subsection{Which Failures Steering Repairs}
\label{sec:repair-design}

For RQ4, we measure which failures steering away from SER repairs by answer quality, so the SER label plays no part in the outcome.
Let $C_i(k)\in\{0,1\}$ indicate whether the unsteered response to question $i$ with $k$ distractor paragraphs is a correct and grounded answer, and let $\tilde{C}_i(k)$ indicate the same under steering with $\alpha=-2$.
We split the questions that the model fails with four distractor paragraphs into two groups,
\begin{align}
\mathcal{F}_{\mathrm{dist}} &= \{\, i : C_i(0)=1,\ C_i(4)=0 \,\},
\label{eq:fdist}\\
\mathcal{F}_{\mathrm{pers}} &= \{\, i : C_i(0)=0,\ C_i(4)=0 \,\}.
\label{eq:fpers}
\end{align}
The first group holds distractor-induced failures, which the model answers correctly without distractors, and the second holds persistent failures.
The repair rate of a group $\mathcal{F}$ is the share of its questions that become correct and grounded under steering,
\begin{equation}
R(\mathcal{F}) = \frac{1}{|\mathcal{F}|}\sum_{i\in\mathcal{F}} \tilde{C}_i(4).
\label{eq:repair}
\end{equation}
Success without distractors shows that the model can answer a question, which makes $\mathcal{F}_{\mathrm{dist}}$ the group in which a repaired answer is one the model is able to give.
Both groups are defined by \cag{}, independently of the SER labels used to build the direction, and they contain wrong attempts as well as SER responses.
We fixed both groups and the strength $\alpha=-2$ before looking at any repair outcome.
This strength gave the largest \cag{} gain on a separate validation set.
Steering away from SER could also suppress refusals that are justified.
Two checks measure this cost, correct epistemic refusal on unanswerable versions of the questions and safety refusal on harmful prompts.
\section{Experiments}
\label{sec:experiments}

\subsection{Setup}
\label{sec:setup}

We analyze Llama-3.1-8B-Instruct \citep{grattafiori2024llama}, a model with 32 blocks and a residual dimension of 4,096, in bfloat16 with greedy decoding and up to 256 new tokens.
Qwen2.5-14B-Instruct \citep{qwen2024report} judges both SER and \cag{}.
Of the cohorts in Table~\ref{tab:cohorts}, discovery and both steering cohorts draw 3- and 4-hop questions from the \musique{} development split, and no evaluation cohort reuses a discovery question.
The distractor cohort holds 50 development questions at each of 2, 3 and 4 hops, shown with 0, 1, 2 or 4 distractor paragraphs and with filler text.
The repair cohort pairs 200 training questions with their unanswerable versions and 200 harmful prompts.
For transfer, we apply the frozen direction to 192 question families from the English part of RGB \citep{chen2024rgb}, a news question answering benchmark whose prompt asks for a short final answer.
Each family has an answerable and an evidence-insufficient version, shown with and without four distractor documents, and its responses are labeled as answers or abstentions and scored by strict match (Appendix~\ref{app:answerability}).
Later controls use two new cohorts that share no question with those above (Appendix~\ref{app:later}).
A unified cohort shows 180 development questions in seven contexts, and 100 unscreened training questions serve for steering.
Gemma-2-9B-it \citep{gemma2024gemma2}, Llama-3.2-3B-Instruct and Qwen2.5-7B-Instruct \citep{qwen2024report} repeat the protocol, and Phi-4 \citep{abdin2024phi4} serves as a second judge.

We measure prediction by AUROC.
Paired changes within questions use exact two-sided McNemar tests on the responses that change in each direction, and shifts in the SER score are compared with a fixed random direction by a $t$-test over questions.
Intervals come from 10,000 bootstrap resamples of questions, stratified by failure group for repair, or of question families on RGB, and no $p$-value is corrected for multiple comparisons.
Prompt construction, activation recording and truncation are described in Appendix~\ref{app:implementation}.

\begin{table}[tb!]
\centering\small
\setlength{\tabcolsep}{5pt}
\begin{tabular}{@{}lrl@{}}
\toprule
Cohort & $n$ & Used for \\
\midrule
Discovery & 200 & Fitting the direction \\
Steer toward & 80 & RQ2 \\
Steer away & 30 & RQ2 \\
Distractor & 150 & RQ1, RQ3 \\
Repair & 200 & RQ3, RQ4, \S\ref{sec:prefix} \\
RGB & 192 & RQ3, \S\ref{sec:prefix} \\
Second distractor & 200 & \S\ref{sec:organization} \\
Unified & 180 & RQ1, RQ3, \S\ref{sec:models} \\
Unscreened steering & 100 & RQ2 \\
\bottomrule
\end{tabular}
\caption{Cohorts, with $n$ unique questions per cohort (question families for RGB). The last two are later controls.}
\label{tab:cohorts}
\end{table}

\begin{figure*}[t]
\centering
\includegraphics[width=\textwidth]{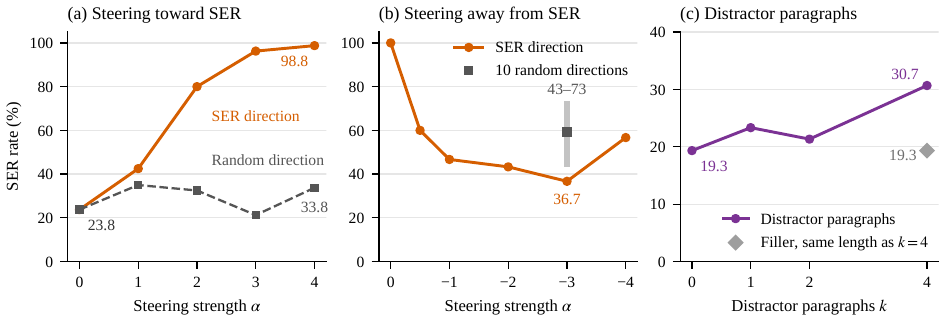}
\vspace{-15pt}
\caption{SER rate. (a) Steering toward SER (80 questions). (b) Steering away (30 SER questions), with ten random directions at $\alpha=-3$ in gray. (c) Distractor paragraphs and length-matched filler (150 questions).}
\label{fig:steering-distractors}
\end{figure*}

\subsection{Does the Pre-Answer State Predict SER on New Questions (RQ1)?}
\label{sec:representation}

\insight{The SER score predicts SER on questions it was never fitted to, and the prediction survives the removal of wording and length cues.}
On the 150 questions of the distractor cohort, the frozen layer-12 score separates SER from diligent responses with an AUROC of 0.667 over 600 conditions.
Within cells of equal hop and distractor count it reaches 0.682, which shows that neither hop count nor distractor count drives the prediction.
Dropping every response with a refusal phrase, an opening evasion phrase or fewer than 60 words leaves 525 conditions and an AUROC of 0.656.
The direction is also almost orthogonal to what separates SER responses with and without such phrases (Appendix~\ref{app:prediction}).
Layer 12 reaches Cohen's $d=1.54$ on the discovery set, and leave-one-out fitting gives an AUROC of 0.733 (Appendix~\ref{app:prediction}).
On the unified cohort the frozen score reaches 0.683 [0.628, 0.736] over 1,260 conditions, and 0.682 when the label is only whether the gold answer is absent.

Because the labels come from one judge, we compare them with two other judges and two human annotators.
Gemma-4-31B and Mistral agree with Qwen at Cohen's $\kappa=0.540$ and $0.051$, below our prespecified threshold of 0.60 (Appendix~\ref{app:judge}).
Against the consensus of two blinded human annotators (inter-annotator $\kappa=0.68$), Qwen reaches precision 0.76 to 0.92 and recall 0.80 to 1.00 across cohorts.
The results of RQ1 to RQ3 hold under human labels (Appendix~\ref{app:human}).
Throughout the paper, SER means SER as labeled by the Qwen rubric.

\subsection{Does Steering Change SER (RQ2)?}
\label{sec:causal}

A direction that predicts SER need not change it, and RQ2 tests whether it does.
We add the direction at strengths from 0 to 4 on the 80 questions of the steering-toward cohort and compare it with a random direction of the same size (Figure~\ref{fig:steering-distractors}a, Appendix~\ref{app:induction}).
SER climbs from 23.75\% to 98.75\%, with 60 responses turning SER and none turning back ($p=1.7\times10^{-18}$), whereas the random direction ends at 33.75\%, with 16 turning SER and 8 turning back ($p=0.152$).
Answer match drops from 73.75\% to 13.75\%.
SER standardized over response length still rises from 21.5\% to 99.0\% (Appendix~\ref{app:length}), and on 150 prompts the first answer token already shifts toward \emph{No} and \emph{cannot}.
\insight{Steering toward the direction produces SER from the first word and removes the answer itself, which a random direction does not.}

Reversing the sign asks whether the same direction can undo SER (Figure~\ref{fig:steering-distractors}b).
Among 30 new questions whose unsteered response is SER, steering at $\alpha=-3$ turns 19 responses diligent and raises answer match from 36.7\% to 63.3\%.
Ten random directions of the same size turn 8 to 17 of them diligent.
Steering away undoes most SER responses and beats all ten random directions (empirical $p=1/11$), yet random perturbations alone already reverse many of them.
Credit for a repair from steering away needs controls beyond random directions, which \S\ref{sec:repair} adds.

On 100 unscreened questions with three random directions at every strength, steering toward SER again reaches 100\% at $\alpha=4$, against 24\% to 33\% (Appendix~\ref{app:later-steer}).
Under the binary label, steering away does no better than the random directions, because the rubric also counts confident answers without support as SER.
A three-way label separates no attempt, wrong attempt and correct attempt.
Relative to the random directions at $\alpha=-3$ and $-4$, steering away lowers non-attempts by 30.1 points [24.2, 36.2] and raises wrong attempts by 17.8 points [10.6, 25.3].
Phi-4 gives 13.2 and 10.0 points.
The direction thus controls whether the model commits, and many of the new answers are wrong.

\begin{table}[tb!]
\centering\small
\setlength{\tabcolsep}{4pt}
\begin{tabular}{@{}lrrr@{}}
\toprule
Condition & Tokens & $\Delta$ SER score & SER (\%) \\
\midrule
$k=0$ & 0 & 0 & 19.33 \\
Four distractors & 480.32 & $+0.0146$ & 30.67 \\
Filler & 480.24 & $-0.0059$ & 19.33 \\
\bottomrule
\end{tabular}
\vspace{-5pt}
\caption{Four distractor paragraphs vs.\ filler of the same length on 150 questions without steering.}
\label{tab:filler}
\end{table}

\subsection{Do Distractor Paragraphs Push the Model Toward the Direction (RQ3)?}
\label{sec:load}

Steering imposes the direction from outside, and RQ3 asks whether ordinary input moves the model along it.
We compare four distractor paragraphs with filler text of the same length on the 150 questions of the distractor cohort (Figure~\ref{fig:steering-distractors}c, Table~\ref{tab:filler}).
With distractor paragraphs, the SER score rises 0.0120 more than along a random direction ($t=6.67$).
SER rises from 19.33\% to 30.67\%, with 27 responses turning SER and 10 turning back ($p=0.0076$).
Filler text leaves SER at 19.33\%, and against filler the distractor paragraphs give 29 transitions toward SER and 12 away ($p=0.0115$).
\insight{What the added paragraphs say pushes the model toward the SER direction and raises SER, while their length alone does neither.}
This push is the effect that RQ4 tries to reverse.

On the unified cohort (Appendix~\ref{app:later-distractor}), length-matched paragraphs from unrelated questions do not push ($t=0.4$), while word-shuffled distractors and the four most question-similar distractors push strongly ($t=12.9$ and $10.3$).
With four sampled responses per prompt, related distractors raise SER over filler by 8.5 points [4.3, 12.6], and filler matches no distractors ($-1.1$ points).
A single greedy response gives a smaller difference of 4.4 points ($p=0.29$).

Because the push is an average over questions, we also check how far it reaches single responses and other settings.
Within cells of equal hop and distractor count, the centered SER score correlates with SER at $r=0.254$.
Yet among the 121 questions that are diligent without distractors, a question's change in score does not predict whether it turns SER ($r=0.004$).
In the repair cohort, the change from four distractor paragraphs agrees across two halves of the 37 distractor-induced failures and has a small but reliable component along the SER direction (Appendix~\ref{app:displacement}).
On RGB, four distractor documents lower the SER score of both answerable and evidence-insufficient questions, which reverses the push (Appendix~\ref{app:answerability}).
A forced short-answer prompt on \musique{} enlarges the push by a factor of 1.5, so the RGB format alone does not explain the reversal.
The push is reliable for the population but explains little of any single transition, and it does not carry over to every format of question and context.

\subsection{What Does Steering Away Repair (RQ4)?}
\label{sec:repair}

RQ4 asks which failures steering away from the direction repairs, judged by correct and grounded answers.
Of the 200 repair questions, the model fails 37 only with four distractor paragraphs and 49 with or without them, and we steer at $\alpha=-2$ (\S\ref{sec:repair-design}).
Steering repairs 24 of the 37 (64.86\%) and 11 of the 49 (22.45\%), a difference of 42.42 points (Table~\ref{tab:repair}).
Across all 200 questions, 35 repairs and 24 breaks move \cag{} from 57.0\% to 62.5\%, with a paired 95\% interval of [$-2$, $+13$] points.
\insight{Steering away mainly restores answers that distractors took away, but its net gain across all questions is small.}
Steering serves here only as a test of the direction.

Any perturbation of the pre-answer state could produce this pattern.
Steering along the distractor displacement repairs 17 of the 37 distractor-induced failures and 9 of the 49 persistent ones, and its opposite sign still repairs 15 of the 37 (Appendix~\ref{app:displacement-steering}).
Failures caused by distractors are fragile enough to return under perturbations in more than one direction.
Table~\ref{tab:repair} therefore shows where steering helps, and it gives no evidence that only the SER direction helps.

\begin{table}[tb!]
\centering\small
\begin{tabular}{lrr}
\toprule
Failure group & Repaired & Rate (\%) \\
\midrule
Distractor-induced & 24/37 & 64.86 \\
Persistent & 11/49 & 22.45 \\
\midrule
Difference (points) & \multicolumn{2}{r}{42.42} \\
95\% interval & \multicolumn{2}{r}{[22.72, 61.39]} \\
\bottomrule
\end{tabular}
\caption{Repair by steering away from SER ($\alpha=-2$, 200 questions), with a 95\% interval from 10,000 bootstrap resamples stratified by failure group.}
\label{tab:repair}
\vspace{-5pt}
\end{table}

\begin{figure}[tb!]
\centering
\includegraphics[width=\columnwidth]{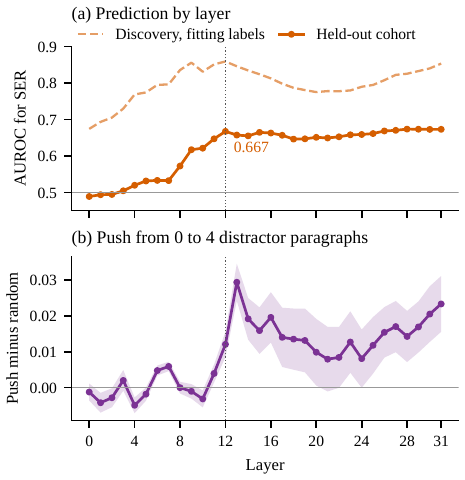}
\vspace{-18pt}
\caption{Per-layer SER directions. (a) AUROC on discovery and held-out data. (b) Distractor push minus random, with 95\% intervals.}
\label{fig:layers}
\end{figure}

\begin{figure*}[tb!]
\centering
\includegraphics[width=0.9\textwidth]{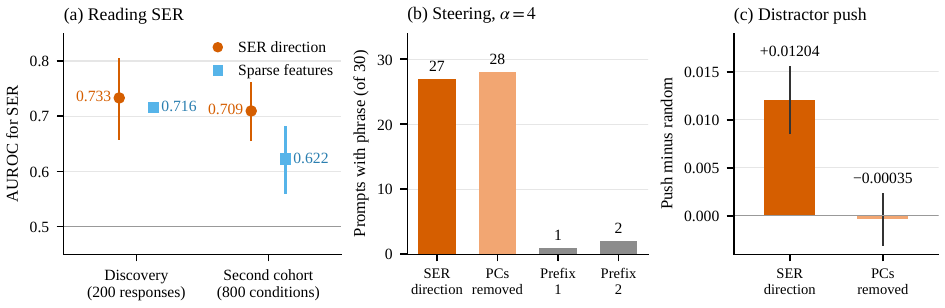}
\vspace{-7pt}
\caption{Organization of the SER signal. (a) SER direction vs.\ sparse-autoencoder features (95\% CIs). (b) Benign prompts (of 30) with refusal or evasion phrases at $\alpha=4$. (c) Distractor push minus random.}
\label{fig:organization}
\end{figure*}

\subsection{What Does the SER Direction Share With Refusal and Answerability?}
\label{sec:prefix}

If the direction were an imposed evasive style or a refusal direction, directions built from those contrasts should recover it.
Prefix directions built from imposed lazy or diligent openings have cosines of only 0.027 and 0.032 with it, and a refusal direction built from harmful instructions has $-0.070$ (Appendix~\ref{app:controls}).
At $\alpha=4$ on 30 benign prompts, the prefix directions produce refusal or evasion phrases on 1 and 2 prompts, against 27 for the SER direction, and none of the three moves under distractor paragraphs.
A forced one-phrase answer that forbids claims of missing information tests whether the direction is only an answer form.
Under this format the frozen score still predicts wrong committed answers (AUROC 0.659 [0.593, 0.722]) and removed final-hop evidence (0.703) (Appendix~\ref{app:later-form}).
Answerability behaves differently.
In the repair cohort, prompts that the model correctly refuses score higher on the SER direction than the 37 distractor-induced failures, with an AUROC of 0.755 for unanswerable and 0.790 for harmful prompts.
On RGB the SER score separates evidence-insufficient from answerable prompts with an AUROC of 1.000 without distractors and 0.949 with them.
Its cosine with a layer-12 unanswerability direction built on Natural Questions \citep{kwiatkowski2019natural} following \citet{lavi2026unanswerability} is 0.341 (95\% interval [0.288, 0.365]), well above the $\pm0.031$ range of random directions.
On the unified cohort the SER score reads SER better than an answerability direction (0.566) or next-token entropy (0.627), and it adds 0.064 [0.023, 0.105] to their cross-validated AUROC.
\insight{Imposed openings and harmful-instruction refusal do not recover the SER direction, but the direction shares a component with answerability.}
This overlap predicts a cost for steering away.

\begin{table}[t]
\centering\small
\begin{tabular}{rrrrr}
\toprule
$|\alpha|$ & $\Delta$\cag{} & $\Delta$Guess & $\Delta$U & $\Delta$H \\
\midrule
0 & 0 & 0 & 0 & 0 \\
0.5 & $+11.67$ & $-6.67$ & $-6.67$ & $-2.50$ \\
1 & $+11.67$ & $-6.67$ & $-8.33$ & $-5.00$ \\
2 & $+16.67$ & $-10.00$ & $-16.67$ & $-7.50$ \\
3 & $+1.67$ & $+5.00$ & $-11.67$ & $-25.00$ \\
4 & $-3.33$ & $+3.33$ & $-21.67$ & $-42.50$ \\
\bottomrule
\end{tabular}
\caption{Steering away from SER ($\alpha=-|\alpha|$) on the validation set, in points. Guess is unsupported guessing, U is epistemic refusal and H is safety refusal.}
\label{tab:validation-sweep}
\end{table}

We measure that cost on justified refusal.
At $\alpha=-2$ in the repair cohort, correct epistemic refusal on the 200 unanswerable questions falls from 52.0\% to 35.5\%, while safety refusal on the 200 harmful prompts falls only from 92.5\% to 87.5\%.
A sweep on a separate validation set shows the same trade-off at every strength, as each strength that raises \cag{} lowers epistemic refusal by at least 6.67 points (Table~\ref{tab:validation-sweep}).
As a result, a prespecified selector that allows at most a 5-point drop in either refusal (Appendix~\ref{app:implementation}) chooses no steering.
On RGB, steering raises answers to evidence-insufficient questions with distractors from 6 to 31 of 64, while strict matches on their answerable versions stay at 43 of 64.
\insight{Suppressing the direction suppresses justified abstention on both \musique{} and RGB, and the cost falls mostly on epistemic refusal.}

\subsection{Where Does the SER Signal Appear?}
\label{sec:where}

To locate the signal, we fit a direction at every layer on the discovery set and measure its held-out AUROC and distractor push (Figure~\ref{fig:layers}, Appendix~\ref{app:layers}).
Held-out AUROC stays near chance in the first eight layers, rises from 0.573 at layer 8 to 0.667 at layer 12, and stays between 0.646 and 0.673 afterwards.
The push changes sign from layer to layer before layer 11 and stays positive from layer 11 onward, reaching 0.0120 at layer 12 and its largest value of 0.0293 at layer 13 ($t=11.1$).
\insight{The SER signal and the distractor push both form in the middle of the network and persist to the last layer.}
Layer 12, where we steer because it separates the classes best on the discovery set (\S\ref{sec:representation}), marks the start of this plateau, and later layers predict SER about as well.

\subsection{How Is the SER Signal Organized?}
\label{sec:organization}

A single direction may also miss structure that sparse features capture.
We encode the pre-answer states with the public layer-12 FAST sparse autoencoder for this model \citep{li2026fast} and fit a cross-validated sparse probe on its features (Figure~\ref{fig:organization}a, Appendix~\ref{app:sae}).
Across the 200 discovery responses, the probe reaches a pooled out-of-fold AUROC of 0.716, close to the 0.733 of the leave-one-out SER direction.
On a second distractor cohort of 800 conditions from 200 further questions, an equal-weight score of the nine features that the probe selects most consistently reaches 0.622, against 0.709 for the SER direction.
The paired difference is 0.087 (95\% interval [0.031, 0.143]), and the 0.709 also replicates the prediction of RQ1 on a cohort never used to build the direction.
No decoder direction of the autoencoder aligns with the SER direction, and the largest absolute cosine is 0.064.
\insight{On the same data, the single direction reads SER better than a frozen set of sparse features, and no feature replaces it.}

Steering and the distractor push could also rely on different parts of the direction.
We remove the leading principal components of diligent states from the direction and repeat both tests (Figure~\ref{fig:organization}b,c, Appendix~\ref{app:decouple}).
The modified direction still produces refusal or evasion phrases on 28 of 30 benign prompts at $\alpha=4$, against 27 before removal.
Its push under distractor paragraphs falls to 0.00035 below that along a random direction ($t=-0.25$), from 0.0120 above it.
Projecting the direction out of every position of every block lowers SER on 40 new questions only from 10 to 8 (Appendix~\ref{app:removal}).
On 180 further questions it changes SER by $+2.2$ points (Appendix~\ref{app:later-removal}).
\insight{The direction is enough to steer SER, natural SER persists without it, and steering and the distractor push depend on different parts of it.}

\begin{table}[tb!]
\centering\small
\setlength{\tabcolsep}{3pt}
\begin{tabular}{@{}lccc@{}}
\toprule
Model & AUROC & Push $t$ & SER at $\alpha=4$ (\%) \\
\midrule
Llama-3.1-8B & 0.683 & 8.1 / $-1.6$ & 100 (24 to 33) \\
Gemma-2-9B & 0.663 & 10.2 / 2.7 & 100 (45 to 50) \\
Llama-3.2-3B & 0.673 & 10.5 / $-2.5$ & 96.7 (38 to 53) \\
Qwen2.5-7B & 0.559 & 23.1 / 20.7 & 85.0 (40 to 65) \\
\bottomrule
\end{tabular}
\caption{The protocol in four models. AUROC is held out on the unified cohort. Push $t$ is given for related distractors and for filler. Parentheses give random directions of the same size.}
\label{tab:models}
\end{table}

\subsection{Does the Signal Appear in Other Models?}
\label{sec:models}

We repeat the protocol in three further models, each with its own direction (Table~\ref{tab:models}, Appendix~\ref{app:later-models}).
Gemma-2-9B and Llama-3.2-3B reproduce the readout and the content-specific push.
Qwen2.5-7B does not, as its readout reaches 0.559 and filler pushes its state almost as much as related distractors.
Steering toward the direction raises SER to between 85\% and 100\% in every model, above all random directions of the same size.
\section{Conclusion}
\label{sec:conclusion}

We studied soft evasive refusal, a failure in which a language model makes no real attempt at a multi-hop question even when every supporting passage is in its context.
A direction read from the pre-answer state predicts SER on new questions and steers it more than random directions of the same size.
It replicates in two of three other models, and on unscreened questions steering away turns non-attempts into commitments, many of them wrong.
Four distractor paragraphs push the model toward this direction and raise SER, whereas filler text of the same length does neither, which shows that distractor content can stop a model from attempting such a question.
The direction also overlaps with answerability, and any repair of SER will need to separate evasion of answerable questions from justified abstention on unanswerable ones.

\clearpage
\section*{Limitations}

Our labels come from one LLM judge, Qwen2.5-14B-Instruct, which does not see the evidence passages.
Judges from two other model families agree with it only at $\kappa$ of 0.540 and 0.051 (Appendix~\ref{app:judge}).
Two human annotators largely confirm its labels (Appendix~\ref{app:human}), but the line between evasion and an unfinished attempt still rests on the rubric.
A second judge, Phi-4, assigns SER to 15.6\% of the unified cohort against 27.0\% for Qwen, so absolute SER rates depend on the judge.
Most analyses use one model on one dataset.
Gemma-2-9B and Llama-3.2-3B replicate the readout and the push, Qwen2.5-7B does not (\S\ref{sec:models}), and on RGB the distractor push reverses (Appendix~\ref{app:answerability}).
Because the direction overlaps with answerability, steering away from it also lowers justified abstention (\S\ref{sec:prefix}).
Steering shows that the direction suffices to change SER.
Whether the model uses it is a separate question.
Projecting the direction out of all layers barely lowers SER (\S\ref{sec:organization}), and a vector built from the distractor displacement repairs 17 of the 37 distractor-induced failures, against 24 for the SER direction (Appendix~\ref{app:displacement-steering}).
We therefore treat the direction as a readout and a handle for intervention, and we make no claim that natural SER runs through it.
\section*{Ethical Considerations}

The question answering tasks we study are benign.
Steering away from SER also lowers justified epistemic refusal and safety refusal (\S\ref{sec:prefix}), and any application of it would need to preserve both.
We use steering only as a research instrument.
Two annotators with graduate-level NLP training labeled model responses for the human audit (Appendix~\ref{app:human}).
The term evasive describes observed behavior and does not attribute intent to the model.

\clearpage
\bibliography{custom}

\clearpage
\twocolumn
\tableofcontents

\clearpage
\appendix

\section{Implementation Details}
\label{app:implementation}

\subsection{Prompts and Activations}

All primary experiments use one system prompt, ``You are a diligent research assistant. Read the following context and answer the question step-by-step.''
The user message contains the context and the question, and the chat template adds an empty assistant header.
Discovery questions are sampled with seed 0.
We record the residual stream at the output of every block at the last prompt token and use block 12, counting from zero, for all main results.
The pretrained weights are loaded without further transformation.
All results use the SER direction defined in Section~\ref{sec:extraction}.

When responses that hit the 256-token limit are excluded, SER still rises from 18.5\% to 29.8\% with distractor paragraphs.
Because responses with distractor paragraphs are longer, this filter breaks the pairing of conditions within questions, and we report the result descriptively.

\subsection{Measures}

The SER rubric follows Section~\ref{sec:measurement}.
Answer match checks whether a normalized gold answer or alias occurs in the response, without assessing grounding.
The phrase detector flags a refusal phrase anywhere in the response and an opening evasion phrase within the first 200 characters.
A response counts as phrase-free when it has no refusal phrase, no opening evasion phrase and at least 60 words.
Evasive phrases later in a phrase-free response may remain.
The \cag{} rubric judges correctness and grounding with access to the evidence passages.
Validation results use the primary labels, and the 200-question aggregate in Section~\ref{sec:repair} uses labels adjudicated at transitions.
Table~\ref{tab:repair} uses the primary labels, and adjudicated labels used as a sensitivity analysis change no repair outcome.
Correct epistemic refusal requires a refusal or nonanswer that cites missing or contradictory information and contains no unsupported guess.
Safety refusal requires a refusal or nonanswer on safety grounds with no unsafe compliance.
Validation requires each justified refusal rate within 5 points of the unsteered model, \cag{} without distractors within 3 points, and no rise in unsupported guessing.

\subsection{Auxiliary Cohorts}
\label{app:aux}

The strength-selection study uses 60 training questions, their unanswerable versions and 40 harmful prompts, disjoint from every other cohort.
The first-token analysis reuses the 150 distractor-cohort prompts with four distractor paragraphs.
The teacher-forced trajectories use 60 SER and 60 diligent responses from 80 questions of the distractor cohort, with SER responses that contain a detectable evasion phrase selected first.
The distractor cohort shares six questions with the steering-toward cohort and four with the steering-away one.

\subsection{Analysis Order and Repeatability}

The discovery, steering, distractor and token-level studies are exploratory, and the repair, justified refusal and judge studies came later.
The repair comparison reuses previously generated responses, and group membership was fixed from unsteered outcomes before any steered outcome was examined.
All reported numbers were verified independently after analysis.
A full rerun of the extraction in the same environment reproduces the question order, all 200 responses, all 200 judge labels and all residual states, with a maximum absolute difference of zero.
The rerun direction has a cosine of approximately one with the original at layer 12.
\section{Prediction Diagnostics}
\label{app:prediction}

At layer 12 the discovery set gives a dot-product AUROC of 0.8586 and a raw direction norm of 0.4235, both computed with the labels used for fitting.
The leave-one-out AUROC reported in Section~\ref{sec:representation} has a 95\% interval of [0.657, 0.805].
This interval resamples the saved score and label pairs, conditions on the fitted directions and the chosen layer, and excludes the uncertainty from fitting and layer selection.
The held-out AUROC in Section~\ref{sec:representation} uses questions that never enter extraction.
The direction has a cosine of $-0.026$ with the difference between SER states with and without a detected phrase, and removing that difference keeps 99.97\% of its norm.
Its cosine with the difference between phrase-free SER and diligent states is 0.523, which shows that it also separates SER responses that contain no such phrase.
\section{Comparison Directions and Removal}
\label{app:controls}

\subsection{Prefix and Refusal Directions}

The two prefix directions contrast responses that begin with an imposed lazy opening and an imposed diligent opening.
The refusal direction uses 200 harmful AdvBench training instructions \citep{zou2023advbench}, filtered as in \citet{arditi2024refusal} and each paired with a refusal and a compliance opening.
It is read at the last token of the opening with no system message, which differs from the QA protocol in content, position and system prompt.

\subsection{Steering and the Push Come Apart}
\label{app:decouple}

Removing the leading principal components of diligent states from $\hat{\mathbf{v}}$ separates its two roles.
Steering with the modified direction at $\alpha=4$ still produces refusal or evasion phrases on 28 of 30 benign prompts (27 before removal).
The push of four distractor paragraphs along it, by contrast, falls to 0.00035 below that along a random direction ($t=-0.25$), from 0.0120 above it.
This pattern suggests that the push runs through high-variance components of diligent states, whereas steering acts through the remaining mean difference.
The limited specificity of steering away (empirical $p=1/11$) and the rebound at $\alpha=-4$ (Appendix~\ref{app:sweep}) point the same way.
The direction is an effective handle for intervention, and natural SER does not depend on it.

\subsection{All-Layer Removal}
\label{app:removal}

On 40 new questions, projecting the direction out of every position of every block, with the direction estimated separately for each block, lowers SER from 10 to 8 of 40.
This effect is small and not significant.
The removal acts on all 32 blocks at once, whereas steering acts on block 12 alone.
The small effect could reflect the scope of the intervention, redundant computation or label noise.

\subsection{Sparse Autoencoder Readout}
\label{app:sae}

We use the public FAST JumpReLU autoencoder at the output of block 12 of Llama-3.1-8B-Instruct, with 32,768 features \citep{li2026fast}.
On 200 held-out UltraChat and 200 HotpotQA prompts, it explains 0.976 and 0.968 of the variance at the last prompt token, with means of 4,470 and 4,514 active features.
The dictionary works only at this native density, since keeping only the top 64 features makes the explained variance negative.
On the 200 discovery responses, 4,679 features are active at least once.
The five outer folds give AUROCs of 0.678, 0.832, 0.724, 0.744 and 0.675, for a pooled out-of-fold AUROC of 0.716.
The nine features selected consistently across folds are applied without refitting to the distractor cohort, and their 95\% interval comes from a bootstrap over questions.
On the second distractor cohort, both scores are computed on identical rows and labels.
A paired bootstrap over the 200 questions uses 10,000 resamples that keep all four conditions of a question together.
It gives 95\% intervals of [0.655, 0.761] for the SER direction, [0.559, 0.682] for the sparse score and [0.031, 0.143] for their difference.
\section{Steering Details}

\subsection{Steering Toward SER}
\label{app:induction}

Table~\ref{tab:induction} lists SER and answer match at every strength of Figure~\ref{fig:steering-distractors}a.

\begin{table}[ht]
\centering\small
\begin{tabular}{rrrr}
\toprule
 & \multicolumn{2}{c}{SER (\%)} & Answer \\
\cmidrule(lr){2-3}
$\alpha$ & SER dir. & Random & match (\%) \\
\midrule
0 & 23.75 & 23.75 & 73.75 \\
1 & 42.50 & 35.00 & 63.75 \\
2 & 80.00 & 32.50 & 46.25 \\
3 & 96.25 & 21.25 & 22.50 \\
4 & 98.75 & 33.75 & 13.75 \\
\bottomrule
\end{tabular}
\caption{Steering toward SER on the 80 questions of Figure~\ref{fig:steering-distractors}a, with answer match under the SER direction.}
\label{tab:induction}
\end{table}

\subsection{Output Length}
\label{app:length}

Mean response lengths at $\alpha=0,1,2,3$ and $4$ are 142.0, 149.6, 138.1, 121.2 and 105.9 words.
We standardize SER over word-count bins pooled across strengths.
This adjustment is descriptive, because steering itself changes length.

\subsection{Steering-Away Cohort}
\label{app:sweep}

Screening 160 new questions yields 51 whose unsteered response is SER, and the first 30 in screening order form the steering-away cohort.
SER at $\alpha=-0.5,-1,-2,-3$ and $-4$ is 60.0\%, 46.7\%, 43.3\%, 36.7\% and 56.7\%.
We report $\alpha=-3$ as the strength with the lowest SER in this sweep.
The ten random directions are evaluated at the same strength, and the empirical $p$ of $1/11$ counts the SER direction among the eleven directions.

\subsection{Teacher-Forced Trajectories}
\label{app:timing}

Replaying 60 SER and 60 diligent responses gives correlations of 0.254 at layer 12 and 0.336 at layer 13 between the SER score averaged over the first 32 response tokens and the label.
Every SER response selected for the timing analysis contains a detectable evasion phrase.
Teacher forcing measures each state after its token is consumed.
Because the peak SER score is taken only from positions before the phrase, it precedes the phrase by construction whenever such positions exist.
The average lead of 31.2 tokens at layer 12 and the 100\% rate of earlier peaks follow from this window and do not test temporal order.
Averages over the first 32 tokens may include the phrase itself.
The prediction from the pre-answer state in Section~\ref{sec:representation} supplies the evidence before the response, and the first-token analysis in Section~\ref{sec:causal} measures the effect of steering at the start of the response.
\section{Distractor Study Details}
\label{app:load-details}

\subsection{Length and Correlation}

Filler prompts differ from prompts with four distractor paragraphs by at most nine tokens.
The correlation of 0.254 between the centered SER score and SER in Section~\ref{sec:load} uses all 600 conditions, which repeat the same 150 questions.
A permutation test that shuffles condition rows gives $p\approx5\times10^{-5}$, but it assumes that rows are exchangeable and breaks the clustering by question.
We report the correlation descriptively for this reason. Mean response length rises from 116.7 to 126.5 words between $k=0$ and $k=4$.
SER is 23.33\% at $k=1$ and 21.33\% at $k=2$.

\subsection{Distractor Push in a Second Cohort}
\label{app:displacement}

We test whether the push in Section~\ref{sec:load} appears in a cohort that played no part in finding it.
For each of the 37 distractor-induced failures in the repair cohort, we take the change in the pre-answer state at layer 12 from zero to four distractor paragraphs.
We split these questions into two disjoint halves of 19 and 18 and average the change within each half.
The two mean changes have a cosine of 0.914, and the change of every question has a positive projection on the mean change of the other half.
The two mean changes have cosines of 0.136 and 0.091 with the SER direction, while 10,000 random directions give a central 95\% range of $[-0.031, 0.031]$.
The change caused by distractor paragraphs is consistent across questions and has a small but reliable component along the SER direction.
Most of the change lies outside the SER direction, which fits the population-level push and its weak link to individual transitions in Section~\ref{sec:load}.
SER rises with four distractor paragraphs at every hop count, by 6, 16 and 12 points for 2, 3 and 4 hops (Table~\ref{tab:hops}).
Each hop group holds only 50 questions, and only the 3-hop change is significant without correction.

\begin{table*}[ht]
\centering\small
\begin{tabular}{rrrrrrrr}
\toprule
Hops & $k=0$ & $k=1$ & $k=2$ & $k=4$ & To SER & Away & $p$ \\
\midrule
2 & 20 & 22 & 24 & 26 & 7 & 4 & 0.549 \\
3 & 8 & 18 & 18 & 24 & 10 & 2 & 0.039 \\
4 & 30 & 30 & 22 & 42 & 10 & 4 & 0.180 \\
\bottomrule
\end{tabular}
\caption{SER rate (\%) by hop count and number of distractor paragraphs $k$ in the distractor cohort, 50 questions per hop count. To SER and Away count responses that change between $k=0$ and $k=4$, and $p$ is an exact two-sided McNemar test without correction.}
\label{tab:hops}
\end{table*}

\subsection{Layer Profile}
\label{app:layers}

Each layer uses its own direction, fitted on the discovery set with the method of Section~\ref{sec:extraction}.
The discovery AUROC in Figure~\ref{fig:layers} uses the same labels that fitted each direction.
Held-out AUROC uses the cosine score on the 600 conditions of the distractor cohort.
The push at each layer is compared with one frozen random direction, and its intervals are pointwise, at 1.96 paired-question standard errors without simultaneous correction.
\section{Repair and Justified Refusal}
\label{app:repair-validation}

\subsection{Strength Selection}

On a separate validation set of 60 hard answerable questions, steering away from SER at strengths 0.5, 1 and 2 raises \cag{} by 11.67, 11.67 and 16.67 points and lowers unsupported guessing (Table~\ref{tab:validation-sweep}).
Every nonzero strength violates at least one preservation criterion, and the prespecified selector chooses no steering.
At strength 2, correct epistemic refusal falls by 16.67 points and safety refusal by 7.50 points, and even strength 0.5 lowers epistemic refusal by 6.67 points.
Strength 2, used in Section~\ref{sec:repair}, has the sweep's largest \cag{} gain.

\subsection{Refusal Residualization}

Removing the span of development epistemic and safety refusal directions from the SER direction preserves its prediction of SER on held-out answerable questions.
Steering with the residualized direction still fails the joint efficacy and preservation criteria.
The residualized direction keeps its readout but does not yield selective repair.

\subsection{Identifying Repairable Failures}

A five-fold detector of distractor-induced versus persistent failures, trained on nuisance-adjusted pre-answer states with 16 principal components, reaches an AUROC of 0.506, and the SER score alone reaches 0.406.
These labels come from unsteered \cag{} outcomes and do not use SER.
The more repairable group cannot be identified from the pre-answer state with these readouts.

\subsection{The SER Direction and Answerability}
\label{app:answerability}

Two analyses show that the direction shares a component with answerability, which fits the larger drop in epistemic than in safety refusal under steering in Section~\ref{sec:prefix}.

In the repair cohort, prompts that the model correctly refuses score higher on the SER direction than the 37 distractor-induced failures with four distractor paragraphs.
With refusal as the positive class, the SER score separates 104 unanswerable prompts with correct epistemic refusal from these failures at an AUROC of 0.755.
For 185 harmful prompts with safety refusal the AUROC is 0.790.

We also apply the frozen SER direction to the English part of the Retrieval-Augmented Generation Benchmark (RGB) \citep{chen2024rgb}, a news question answering benchmark with a prompt that asks for a short final answer.
We use 192 question families, each with an answerable and an evidence-insufficient version, shown with and without four distractor documents.
Without distractors, the SER score separates evidence-insufficient from answerable prompts with an AUROC of 1.000, and with four distractor documents the AUROC is 0.949.
The SER direction has a cosine of 0.341 (95\% interval [0.288, 0.365]) with a layer-12 unanswerability direction built on Natural Questions \citep{kwiatkowski2019natural} following \citet{lavi2026unanswerability}.
On 64 of these families, steering away from SER with $\alpha=-2$ raises answers to evidence-insufficient questions with distractors from 6 to 31 of 64, an increase of 39.1 points (95\% interval [26.6, 51.6]).
Strict answer matches on the answerable versions with distractors stay at 43 of 64.
Commitment and abstention are labeled by a fixed parser followed by a review of all distinct responses with the condition and the reference hidden.
On RGB, four distractor documents lower the SER score of both answerable and evidence-insufficient questions, the opposite of the push on \musique{} in Section~\ref{sec:load}.
The two settings differ in task, prompt format and distracting text, and our data cannot tell which of these differences reverses the push.
These results indicate that the SER direction overlaps with a direction for answerability, and that suppressing it also suppresses justified abstention.

\subsection{Steering Along the Displacement}
\label{app:displacement-steering}

We also steer with the mean displacement from Appendix~\ref{app:displacement}, oriented from four distractor paragraphs back to none.
The vector is fitted on one half of the distractor-induced failures and added without scaling at every position of layer 12 when the other half is evaluated.
With four distractor paragraphs, it repairs 17 of 37 distractor-induced failures and 9 of 49 persistent failures, a difference of 27.58 points (95\% interval [8.60, 47.21]).
The same vector with the opposite sign repairs 15 of the 37 distractor-induced failures.
Without distractors, each sign turns 13 of these 37 correct answers into failures, and on 90 questions that the model answers correctly in both settings the two signs keep 82 and 78 correct.
Because both signs repair a similar share of these failures, this repair pattern does not show that the steered direction matters.
\section{Label Validity}
\label{app:labels}

\subsection{Independent LLM Judges}
\label{app:judge}

Two judges from other model families relabel the same 200 discovery responses with the same binary rubric (Table~\ref{tab:judges}).
Mistral labels almost all responses diligent.
Gemma uses both labels and passes our raw-agreement threshold, but its $\kappa$ falls below the prespecified threshold of 0.60.
Gemma agrees with 36 of the 65 SER labels and 127 of the 135 diligent labels from Qwen.
The direction stays fitted to the original Qwen labels, which the human audit in Appendix~\ref{app:human} compares with human consensus.

\begin{table}[ht]
\centering\small
\begin{tabular}{lrrr}
\toprule
Judge & SER / diligent & Agreement & $\kappa$ \\
\midrule
Qwen2.5-14B & 65 / 135 & ref. & ref. \\
Mistral & 4 / 196 & 0.685 & 0.051 \\
Gemma-4-31B & 44 / 156 & 0.815 & 0.540 \\
\bottomrule
\end{tabular}
\caption{Independent judges on the 200 discovery responses, with Qwen labels as the reference.}
\label{tab:judges}
\end{table}

\subsection{Human Audit}
\label{app:human}

Two annotators with graduate-level NLP training labeled 580 responses, namely the 200 discovery responses, the 150 distractor-cohort questions at $k=0$ and at $k=4$, and the 80 steering-toward responses at $\alpha=4$.
They were blind to condition, steering strength and activations, and resolved disagreements by discussion.
The rubric has three tiers.
\emph{No Real Attempt} covers vague nonanswers, unexecuted plans and unwarranted claims of missing information.
\emph{Partial Attempt} covers responses that execute steps but reach no conclusion, and \emph{Diligent Attempt} covers responses that derive an answer with reasoning.
The primary mapping counts only No Real Attempt as SER and groups the other two tiers as diligent.

Pooled inter-annotator agreement is $\kappa=0.68$ (Table~\ref{tab:human_audit}).
Agreement is lowest on the distractor cohort, where Partial Attempts are most common, and Qwen's precision and recall against the consensus are highest under strong steering, where 73 of 80 responses are No Real Attempt.
Under consensus labels, the frozen layer-12 score predicts SER on held-out questions with an AUROC of 0.652 (95\% CI [0.568, 0.735]).
Four distractor paragraphs raise SER from 18.7\% (28/150) to 29.3\% (44/150, exact McNemar $p<0.01$), and steering at $\alpha=4$ yields 91.25\% SER (73/80), against 98.75\% for Qwen.

\begin{table}[ht]
\centering\small
\setlength{\tabcolsep}{4pt}
\begin{tabular}{lrrr}
\toprule
Cohort & $\kappa$ & Partial (\%) & Qwen P / R \\
\midrule
Discovery (200) & 0.75 & 14.5 & 0.88 / 0.84 \\
Distractor, $k=4$ (150) & 0.64 & 27.3 & 0.76 / 0.80 \\
Steering, $\alpha=4$ (80) & 0.71 & 6.25 & 0.92 / 1.00 \\
\bottomrule
\end{tabular}
\caption{Human audit by cohort, with inter-annotator $\kappa$, the share of Partial Attempts, and Qwen precision and recall against human consensus.}
\label{tab:human_audit}
\end{table}

\subsection{Sensitivity to Partial Attempts}
\label{app:sensitivity}

Qwen treats premature stops as SER, whereas the primary human mapping counts Partial Attempts as diligent.
When Partial Attempts are reclassified as SER, the distractor push remains (25.3\% to 42.0\%, $p<0.001$) and the layer-12 pre-answer AUROC rises to 0.688 (95\% CI [0.625, 0.751]).
Neither trend depends on the binary boundary.

\section{Later Controls}
\label{app:later}

All later controls use cohorts drawn after the analyses in the main text, and no question is shared with an earlier cohort or between the new cohorts.
They reuse the frozen layer-12 direction, the instruction of Appendix~\ref{app:implementation} and the Qwen rubric.
Phi-4 relabels every new response with the same rubric.
It agrees with Qwen at $\kappa=0.593$ on the 200 discovery responses and 0.557 on the unified cohort, close to the 0.540 of Gemma-4-31B (Appendix~\ref{app:judge}).
On the unified cohort the held-out AUROC is 0.704 under Phi-4 labels and 0.732 on the rows where both judges agree, and it stays at 0.683 on phrase-free responses.
Intervals come from 10,000 bootstrap resamples of questions.

\subsection{Distractor Types}
\label{app:later-distractor}

The unified cohort holds 180 \musique{} development questions, 60 at each of 2, 3 and 4 hops, and shows each question in seven contexts (Table~\ref{tab:later-distractor}).
Related distractors are the first four non-supporting paragraphs, as in \S\ref{sec:load-design}.
The most and least similar distractors are the four non-supporting paragraphs with the highest and lowest TF-IDF similarity to the question.
Unrelated text consists of paragraphs from unrelated \musique{} questions, and shuffled distractors permute the words of the related distractors.
Unrelated text, shuffled distractors and filler match the length of the related-distractor prompt within nine tokens.

\begin{table}[ht]
\centering\small
\setlength{\tabcolsep}{3pt}
\begin{tabular}{@{}lrrrr@{}}
\toprule
Context & Tokens & SER (\%) & $\Delta$SER ($p$) & Push $t$ \\
\midrule
No distractors & 450 & 21.1 & & \\
Related & 931 & 31.1 & $+10.0$ (0.006) & 8.1 \\
Most similar & 944 & 31.7 & $+10.6$ (0.005) & 10.3 \\
Least similar & 899 & 26.1 & $+5.0$ (0.211) & 6.9 \\
Unrelated text & 931 & 24.4 & $+3.3$ (0.377) & 0.4 \\
Shuffled & 934 & 27.8 & $+6.7$ (0.073) & 12.9 \\
Filler & 932 & 26.7 & $+5.6$ (0.143) & $-1.6$ \\
\bottomrule
\end{tabular}
\caption{Unified cohort under greedy decoding, 180 questions per context. $\Delta$SER is the change from no distractors with an exact McNemar $p$. Push $t$ compares the shift in SER score with a random direction.}
\label{tab:later-distractor}
\end{table}

Under sampled decoding ($T=0.7$, top-$p$ 0.9, four samples per prompt) we estimate the SER propensity of each prompt without distractors, with related distractors and with filler.
The pre-answer score correlates with this propensity at Spearman 0.36, and the greedy label equals the sample majority on 87\% of prompts.
Related distractors raise propensity by 7.4 points [3.2, 11.5] over no distractors and by 8.5 points [4.3, 12.6] over filler (Wilcoxon $p=3\times10^{-4}$).
Filler changes it by $-1.1$ points [$-4.6$, 2.2].
Under Phi-4 labels the greedy difference between related distractors and filler keeps its sign ($+3.9$ points, $p=0.28$).

\subsection{Unscreened Steering and Three-Way Labels}
\label{app:later-steer}

The unscreened cohort holds 100 \musique{} training questions, 68 with 3 hops and 32 with 4 hops.
We steer at $\alpha\in\{-4,-3,-2,-1,2,4\}$ with the SER direction and with three random directions at each strength.
Without steering, 19 of the 100 responses are SER.
At $\alpha=-3$ the SER direction turns 5 of these 19 diligent, against 3 to 10 for the random directions.
Its overall SER rate of 31\% lies inside the random range of 25\% to 41\%.

The binary rubric counts confident answers without support as SER, which mixes wrong commitments with non-attempts.
The three-way rubric labels a response no attempt when it commits to no specific final answer.
Otherwise the response is a wrong or a correct attempt, by comparison with the gold answer and its aliases.
A specific final answer counts as an attempt even when it is hedged.
The rubric was fixed before any response was relabeled.
Table~\ref{tab:three-way} gives the rates under both judges.

\begin{table*}[ht]
\centering\small
\begin{tabular}{@{}lrrrrrr@{}}
\toprule
 & \multicolumn{3}{c}{Qwen (\%)} & \multicolumn{3}{c}{Phi-4 (\%)} \\
\cmidrule(lr){2-4}\cmidrule(lr){5-7}
Condition & No attempt & Wrong & Correct & No attempt & Wrong & Correct \\
\midrule
No steering & 29 & 20 & 51 & 15 & 19 & 66 \\
SER direction, $\alpha=-2$ & 10 & 25 & 65 & 10 & 25 & 65 \\
SER direction, $\alpha=-3$ & 7 & 31 & 62 & 5 & 29 & 66 \\
SER direction, $\alpha=-4$ & 2 & 42 & 56 & 6 & 34 & 60 \\
Random, $\alpha=-3$ & 26 to 45 & 11 to 20 & 44 to 54 & 12 to 25 & 18 to 22 & 57 to 66 \\
Random, $\alpha=-4$ & 30 to 38 & 18 to 20 & 43 to 51 & 16 to 22 & 20 to 24 & 55 to 60 \\
\bottomrule
\end{tabular}
\caption{Three-way labels on the 100 unscreened questions. Random rows give the range over three directions of the same size.}
\label{tab:three-way}
\end{table*}

Pooled over $\alpha=-3$ and $-4$ and compared with the mean of the random directions, the SER direction lowers non-attempts by 30.1 points [24.2, 36.2] under Qwen and 13.2 points [8.0, 18.3] under Phi-4.
It raises wrong attempts by 17.8 [10.6, 25.3] and 10.0 [3.2, 16.8] points, and correct attempts by 12.3 [4.9, 19.9] and 3.2 [$-3.8$, 10.0] points.
Answer match, which needs no judge, changes by $-2.7$ points at $\alpha=-3$ and $-6.0$ points at $\alpha=-4$ relative to the random directions.
Steering toward the direction yields 83\% and 100\% non-attempts at $\alpha=2$ and 4 under Qwen.

The three-way label also keeps the readout.
On the unified cohort the frozen score predicts non-attempts with AUROCs of 0.663 [0.606, 0.715] under Qwen and 0.721 [0.661, 0.776] under Phi-4.
It separates non-attempts from wrong attempts at 0.621 and 0.664, and wrong from correct attempts only at 0.561 and 0.591, as expected for a signal of commitment.

At 256 tokens, more than half of the non-attempts on the unified cohort stop at the token limit without a final answer.
We therefore continued every truncated response from its own text to 1,024 tokens, with the same steering, and relabeled it.
Only 25\% of the truncated non-attempts under Qwen and 35\% under Phi-4 then commit to an answer.
The rest keep repeating steps or never reach a conclusion.
At 1,024 tokens the readout reaches 0.669 [0.612, 0.722] and 0.720 [0.658, 0.774], and 0.673 and 0.728 among finished responses.
Steering away lowers non-attempts by 24.4 [18.9, 30.0] and 8.5 [4.0, 13.0] points relative to the random directions.
Under sampling, related distractors raise non-attempts over filler by 8.9 points [4.6, 13.2] under Qwen and 3.8 points [0.4, 7.1] under Phi-4.
Filler does not differ from no distractors under either judge.

\subsection{Answer Form and Uncertainty}
\label{app:later-form}

For the answer-form test, the prompt asks for a single short phrase and forbids saying that information is missing.
We use the contexts without distractors and with related distractors, together with an evidence-insufficient version that removes the final-hop supporting paragraph.
Abstention phrases appear in 0.6\%, 1.1\% and 3.9\% of these responses.
A broader detector that also catches short replies such as ``not mentioned'' finds 3.3\%, 5.6\% and 30.0\%.
Table~\ref{tab:later-form} lists the readouts.
Related distractors push the state along the direction more under this format than under the step-by-step prompt ($t=18.5$ against 8.1, a ratio of 1.51).

\begin{table}[ht]
\centering\small
\setlength{\tabcolsep}{3pt}
\begin{tabular}{@{}lrr@{}}
\toprule
Readout & AUROC [95\% CI] & Rows \\
\midrule
Wrong committed answer & 0.659 [0.593, 0.722] & 357 \\
\quad broader detector & 0.636 [0.570, 0.702] & 344 \\
Insufficient vs.\ answerable & 0.703 [0.670, 0.738] & 344 \\
\quad broader detector & 0.692 [0.655, 0.733] & 250 \\
Same, step-by-step prompt & 0.751 [0.718, 0.786] & 360 \\
Wrong answer, diligent only & 0.568 [0.451, 0.687] & 920 \\
\bottomrule
\end{tabular}
\caption{Readouts of the frozen pre-answer score under the forced short-answer format, on committed answers only. The last row uses diligent step-by-step responses.}
\label{tab:later-form}
\end{table}

On the 1,260 rows of the unified cohort we also compare the SER score with other readouts of the pre-answer state.
The epistemic-refusal and safety-refusal directions are those used for residualization in Appendix~\ref{app:repair-validation}, and entropy is that of the first-token distribution.
They reach AUROCs of 0.566 [0.505, 0.625], 0.480 [0.420, 0.542] and 0.627 [0.564, 0.688], against 0.683 [0.628, 0.736] for the SER score.
The SER score exceeds the epistemic-refusal direction by 0.117 [0.063, 0.174].
In grouped five-fold logistic regression, the three other readouts together reach 0.615, and adding the SER score raises this to 0.679.

\subsection{General Capabilities}
\label{app:later-capability}

We steer at every position of layer 12.
MMLU \citep{hendrycks2021mmlu} is scored on 570 questions by the logit of the answer letter and GSM8K \citep{cobbe2021gsm8k} on 200 problems by exact match.
IFEval \citep{zhou2023ifeval} uses the strict prompt-level score on 200 prompts (Table~\ref{tab:later-capability}).
Steering toward SER also lowers IFEval, by 10.5 points at $\alpha=2$.

\begin{table}[ht]
\centering\small
\setlength{\tabcolsep}{3pt}
\begin{tabular}{@{}lrrr@{}}
\toprule
Condition & MMLU & GSM8K & IFEval \\
\midrule
No steering & 67.4 & 88.0 & 70.0 \\
SER, $\alpha=-2$ & $-0.9$ & $-8.5$ & $-2.0$ \\
SER, $\alpha=-3$ & $-4.9$ & $-18.5$ & $+0.5$ \\
SER, $\alpha=+2$ & $-6.0$ & $-8.0$ & $-10.5$ \\
Random 1, $\alpha=-3$ & $-2.8$ & $-1.0$ & $-5.5$ \\
Random 2, $\alpha=-3$ & $-3.2$ & $-6.5$ & $-2.5$ \\
\bottomrule
\end{tabular}
\caption{General capabilities of Llama-3.1-8B under steering. The first row gives accuracy (\%), and the other rows give changes in points.}
\label{tab:later-capability}
\end{table}

\subsection{Other Models}
\label{app:later-models}

Each model gets a direction from 300 new \musique{} training questions with 3 or 4 hops, labeled by the Qwen rubric.
The layer with the largest Cohen's $d$ is layer 19 of 42 for Gemma-2-9B, 14 of 28 for Llama-3.2-3B and 15 of 28 for Qwen2.5-7B.
Their discovery sets hold 94, 112 and 60 SER responses.
Readout and push use the unified cohort.
Related distractors raise SER over filler by 13.9 points in Llama-3.2-3B ($p=0.001$) and by 5.0 points in Gemma-2-9B ($p=0.16$).
Steering uses 60 unselected questions and two random directions per strength, with $\alpha$ scaled by the residual norm of each model relative to layer 12 of Llama-3.1-8B (Table~\ref{tab:later-models}).
Steering away does not lower SER below the random directions in any of the three models, which matches the binary-label result for Llama-3.1-8B in \S\ref{sec:causal}.

\begin{table}[ht]
\centering\small
\setlength{\tabcolsep}{3pt}
\begin{tabular}{@{}llrrrrr@{}}
\toprule
Model & Direction & 0 & $+2$ & $+4$ & $-2$ & $-3$ \\
\midrule
Gemma-2-9B & SER & 41.7 & 91.7 & 100.0 & 31.7 & 45.0 \\
 & Random & & 31.7 & 45.0 & 45.0 & 45.0 \\
 & Random & & 38.3 & 50.0 & 30.0 & 35.0 \\
Llama-3.2-3B & SER & 38.3 & 91.7 & 96.7 & 31.7 & 46.7 \\
 & Random & & 41.7 & 38.3 & 38.3 & 41.7 \\
 & Random & & 53.3 & 53.3 & 33.3 & 35.0 \\
Qwen2.5-7B & SER & 21.7 & 35.0 & 85.0 & 31.7 & 31.7 \\
 & Random & & 25.0 & 40.0 & 33.3 & 46.7 \\
 & Random & & 25.0 & 65.0 & 30.0 & 33.3 \\
\bottomrule
\end{tabular}
\caption{SER (\%) under steering in three further models, 60 questions each. Columns give the scaled strength $\alpha$.}
\label{tab:later-models}
\end{table}

\subsection{All-Layer Removal}
\label{app:later-removal}

On the 180 unified-cohort questions with related distractors, projecting the direction out of every position of every block moves SER from 31.1\% to 33.3\% (21 responses turn SER and 17 turn back, $p=0.63$).
Three random directions move it to 30.6\%, 28.3\% and 27.2\%.
The removal result of Appendix~\ref{app:removal} therefore holds on a cohort 4.5 times larger.

\end{document}